\RequirePackage[T1]{fontenc}
\documentclass[letterpaper,10pt,conference]{ieeeconf}

\IEEEoverridecommandlockouts

\usepackage{amsmath,amssymb}
\usepackage{booktabs}
\usepackage{cite}
\usepackage{graphicx}
\usepackage{multirow}
\usepackage{tabularx}
\usepackage{xcolor}
\usepackage{pifont}
\usepackage{flushend} 
\usepackage{hyperref}

\ifdefined\XeTeXversion
  \AtBeginDvi{}
\fi

\definecolor{tablegreen}{RGB}{34,139,74}
\definecolor{tablered}{RGB}{255,80,80}
\DeclareRobustCommand{\yesmark}{\textcolor{green!50!black}{\ding{51}}}
\DeclareRobustCommand{\nomark}{\textcolor{red!75!black}{\ding{55}}}

\ifdefined
\fi

\title{DQ-Flow: Depth-Supervised Query Flow Matching for Humanoid Whole-Body Loco-Manipulation}

\author{
Xinyi Liao\textsuperscript{1},
Yibo Wang\textsuperscript{2},
Hongyi Chen\textsuperscript{2},
Kairan Yao\textsuperscript{2},
Jincheng Fu\textsuperscript{2},
Xiaoyu Ren\textsuperscript{2},
Xueyun Wang\textsuperscript{1}\\
\textsuperscript{1}Beihang University\\
\textsuperscript{2}Phybot Technology Co., Ltd, China
}

\makeatletter
\newcommand{\taskoverviewteaser}{%
  \begin{minipage}{\textwidth}
    \def\@captype{figure}%
\centering
\includegraphics[width=\textwidth]{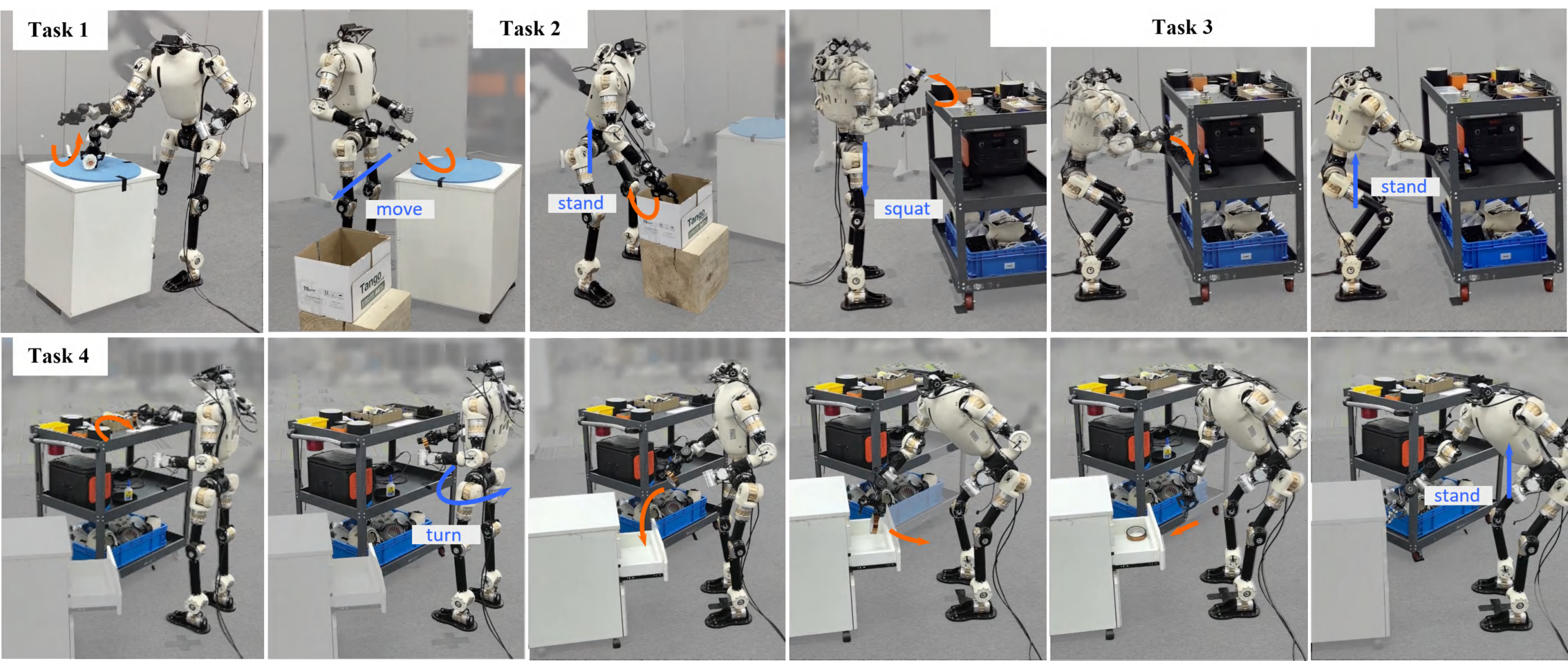}%
\caption{Whole-body task suite.
T1: tabletop shuttlecock grasping (14~s);
T2: shuttlecock transport and box placement (19~s);
T3: glue transfer between cart shelves via squatting (22~s);
T4: tape placement in an open drawer via turning and bending,
followed by drawer closure (25~s).
Parentheses report mean demonstration durations in the training set.}
\label{fig:task_overview}
  \end{minipage}\par\medskip
}
\makeatother
\IEEEaftertitletext{\taskoverviewteaser}

\begin{document}
\maketitle

\begin{abstract}
Humanoid loco-manipulation requires a robot to coordinate object manipulation with whole-body motions, which continuously change the viewpoint and body configuration, making it challenging for visuomotor policies to maintain reliable execution. To address these challenges, 
we present an integrated framework that couples a hybrid whole-body execution interface with \textbf{DQ-Flow}, 
a depth-supervised visuomotor policy for reference generation. 
The execution interface combines RL-based tracking of root and knee/ankle references 
with direct waist–arm and gripper commands, and synchronizes these control paths during asynchronous replanning.
DQ-Flow predicts references for this interface from RGB observations and proprioception. 
During training, learnable depth and action queries interact over a shared RGB–proprioceptive 
spatiotemporal representation, while auxiliary depth supervision encourages query features to 
capture geometric information useful for action generation. The resulting query representation 
conditions a flow-matching U-Net through a residual adapter. Depth is only used for training, 
and we just need a single head-mounted RGB stream and proprioception at deployment. 
We evaluate the full system on four real-world loco-manipulation tasks using a 27-DoF humanoid, 
with task-specific policies trained from 100 demonstrations per task.  
DQ-Flow achieves 61/80 strict successes (76.25\%), compared to 36/80 (45.00\%) for FM U-Net (Base)
under the same control and execution settings. 
A matched $2\times2$ ablation shows complementary benefits from depth supervision and query conditioning, 
with their combination achieving the best overall performance. 
Experiments demonstrate reliable whole-body execution under asynchronous replanning across the evaluated 
real-world humanoid loco-manipulation tasks.
Our project page is available at \url{https://dq-flow.github.io/}.
\end{abstract}

\section{Introduction}
\label{sec:introduction}

Humanoid systems have demonstrated a growing range of whole-body
capabilities, including locomotion, posture transition, and interactive object manipulation~\cite{hu2026openhlm,wei2026psi0,gu2026refinedp,cao2026hiwet,wang2026xloco}.
Some of these recent systems organize these capabilities hierarchically, with an
upper visuomotor policy generating task-level references and a lower
controller tracking them while maintaining balance~\cite{hu2026openhlm,wei2026psi0,gu2026refinedp,cao2026hiwet}.
These works focus on action representation~\cite{hu2026openhlm}, policy learning~\cite{wei2026psi0}, planner--controller coordination~\cite{gu2026refinedp}, 
and reference tracking~\cite{cao2026hiwet}, improving the capability and reliability of hierarchical loco-manipulation systems.
However, reliable upper-level reference
generation under the changing onboard viewpoints, body configurations,
and robot--scene relationships induced by whole-body motion remains
comparatively less explored.

This challenge is particularly pronounced in multi-stage
loco-manipulation, where grasping, locomotion or posture change,
placement, and recovery must be coordinated across stage transitions. The upper policy
must therefore maintain task-relevant visual and proprioceptive context
and continue generating coordinated leg--waist--arm references across
stage transitions.

These stage transitions create substantial geometric variation in the robot’s observations, making spatial understanding particularly important for reference generation. 
Previous work has shown that depth supervision provides geometric training signals and improves
RGB-based manipulation policies~\cite{pang2024depthhelps,yuan2025depthvla,li2025qdepthvla}.
However, geometry alone does not address how the temporal visual and
proprioceptive context should be integrated when the whole-body motion changes
the observation distribution. We therefore investigate a complementary
design in which learnable queries interact with shared RGB--proprioceptive
spatiotemporal memory, while privileged depth supervision shapes the
representation during training.

We present an integrated framework for humanoid whole-body loco-manipulation that combines visuomotor reference generation 
with a hybrid execution stack. Within this framework, we introduce \textbf{DQ-Flow}, a depth-supervised query flow-matching policy for structured whole-body reference generation. Depth and action queries
read shared RGB--proprioceptive memory; training-only depth supervision
shapes their interaction, and the pooled action-query representation
residually conditions an action flow-matching U-Net. In deployment, the
policy requires only a single head-mounted RGB stream and proprioception. Then, a frozen hybrid execution stack converts predicted references into
whole-body motion. An RL controller tracks root and knee/ankle references,
while waist--arm and gripper commands follow direct paths. Timestamp-aligned
committed-prefix replanning synchronizes these paths during asynchronous
inference. Teleoperation and autonomous execution share the same reference
interface, which is fixed in upper-policy comparisons.

Across four real-robot tasks, DQ-Flow achieves 61/80 strict successes
(76.25\%), compared to 36/80 (45.00\%) for the FM U-Net baseline matched
under the same control and execution settings. A matched $2\times2$
ablation shows complementary benefits from depth supervision and query
conditioning. Stage-wise analysis further shows that depth supervision
more consistently benefits grasp acquisition, whereas query conditioning
is more beneficial for post-grasp progression. Separate interface and runtime experiments
further support the hybrid reference representation and asynchronous execution design.

Our contributions are:
\begin{itemize}
    \item \textbf{DQ-Flow, a whole-body visuomotor policy.} DQ-Flow uses training-time depth supervision and introduces depth–action query interaction to condition an action flow-matching U-Net. At deployment, the policy requires only RGB observations and proprioceptive states. 
    \item \textbf{A hybrid whole-body reference and execution interface.} The interface uses RL-based root, knee, and ankle tracking for robust and expressive locomotion, while using a numerical command for the waist, arms, and grippers to achieve precise end-effector tracking.
    \item \textbf{An integrated real-robot system.} We evaluate the system on four humanoid whole-body tasks and conduct component ablations and stage-wise analysis of DQ-Flow, tracking comparisons for the hybrid interface, and timing evaluations of RTC-based asynchronous execution.
\end{itemize}

\section{Related Work}
\label{sec:related}

\subsection{Hierarchical Humanoid Loco-Manipulation}

Hierarchical loco-manipulation systems combine task-level planning with
whole-body feedback control~\cite{rigo2024hierarchical,xie2023hierarchical}. A central design choice in this hierarchy is the reference interface between the upper policy and the low-level controller.
Some prior work explores reference interfaces ranging from hand/base targets
and sparse key-body references to upper-body joints and full-body
poses~\cite{gu2026refinedp,yin2025visualmimic,
ben2025homie,jiang2026wholebodyvla,wei2026psi0,fu2024humanplus,hu2026openhlm}.
Recent studies further show that interface design, demonstration quality, and planner--controller adaptation can strongly affect whole-body execution: 
OpenHLM~\cite{hu2026openhlm} studies how interface expression and demonstration quality affect policy learning and task performance, 
while REFINE-DP~\cite{gu2026refinedp} studies how RL-based planner--controller adaptation can reduce reference--tracking mismatch.
Teleoperation, retargeting, and RL tracking provide complementary tools for collecting demonstrations and executing these references while maintaining balance ~\cite{he2024learning,ze2025twist,araujo2025retargeting,
cheng2024expressive,he2025hover}.
In contrast, our focus is on the upper-level visuomotor problem: generating reliable structured whole-body references from onboard observations under a fixed downstream control stack.

\subsection{Generative Visuomotor Policies and Depth Supervision}

Generative visuomotor policies, including ACT~\cite{zhao2023act},
Diffusion Policy~\cite{chi2023diffusion}, and flow-matching
policies~\cite{lipman2023flow}, provide flexible models for predicting reference trajectories from observations. 
Recent work has improved these policies by incorporating richer representations such as latent motion, 
future observations, or 3-D structure~\cite{ze20243d,chen2025moto,li2026wam4d}. 
In particular, Depth Helps~\cite{pang2024depthhelps}, DepthVLA~\cite{yuan2025depthvla}, and QDepth-VLA~\cite{li2025qdepthvla} incorporate depth information 
or supervision into RGB-based manipulation policies, while HumanPlus~\cite{fu2024humanplus} and $\omega$-0~\cite{li2026omega0} use
auxiliary prediction or query interaction in humanoid control.

However, these directions have largely been studied in isolation: depth-supervised manipulation methods do not explicitly address how geometric 
information should influence temporally coordinated whole-body reference generation, 
while existing humanoid query-based methods do not use privileged depth supervision to structure this interaction.
DQ-Flow bridges these ideas by combining depth-supervised query interaction with whole-body
reference generation for humanoid loco-manipulation under changing
viewpoints and body configurations.

\begin{figure*}[!t]
    \centering
    \includegraphics[width=\linewidth]{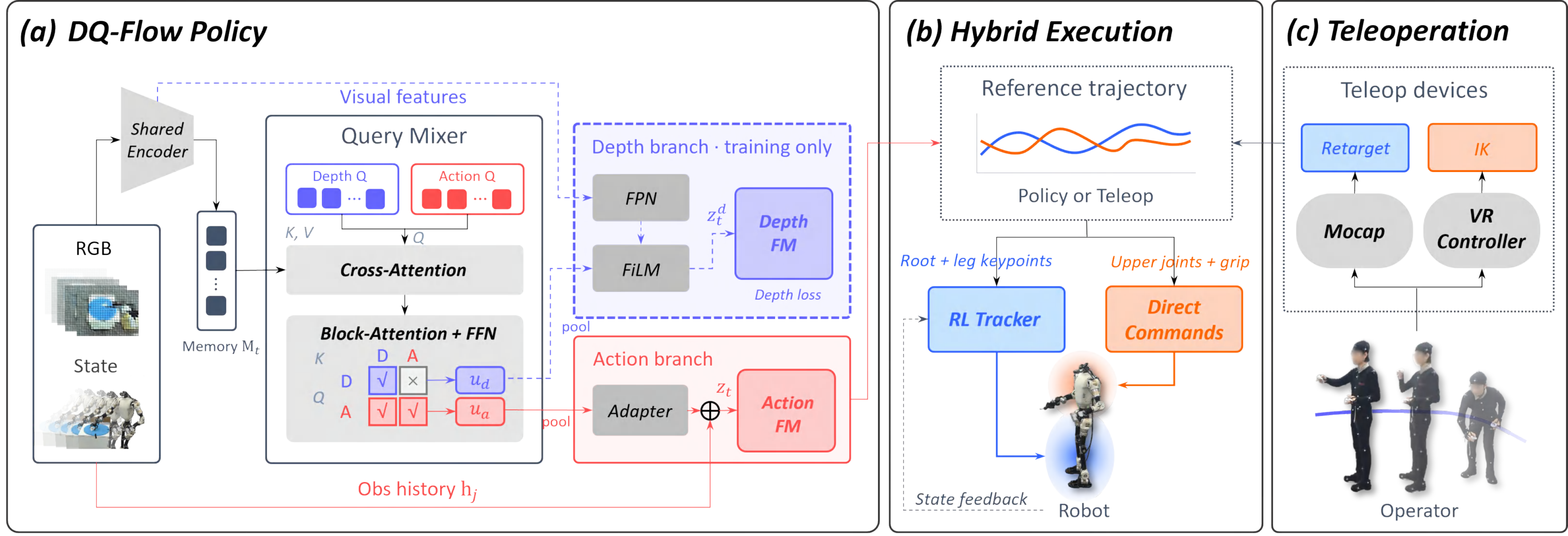}
    \caption{DQ-Flow architecture and the hybrid execution stack. (a) DQ-Flow retains both query groups at deployment; the auxiliary depth-decoding branch is used only during training. (b) A frozen RL controller tracks root and lower-body references, while waist--arm and gripper commands follow direct paths. (c) During teleoperation-based demonstration collection, motion-capture retargeting and VR inverse kinematics share the execution interface in (b).}
    \label{fig:overview}
\end{figure*}

\section{Method}
\label{sec:method}

DQ-Flow generates structured whole-body references for a fixed hybrid
execution stack (Fig.~\ref{fig:overview}). We define its observations
and references, then describe the policy architecture, training, and
asynchronous execution.

\textit{Observation and reference representations.}
At observation step t, DQ-Flow receives a history of five timestamp-aligned RGB--proprioceptive observations
$\mathcal O_t=\{(I_j^{\mathrm{RGB}},\mathbf s_j)\}_{j=t-4}^{t}$,
where $I_j^{\mathrm{RGB}}$ is a head-mounted RGB image and
\begin{equation}
\mathbf s_j=
[\mathbf q_j^{\mathrm{joint}},\boldsymbol\omega_j^{\mathrm{base}},
\bar{\mathbf g}_j^{\mathrm{obs}},\mathbf r_j^{\mathrm{grip,obs}}]
\in\mathbb R^{35}.
\label{eq:observation}
\end{equation}
where $I^{\mathrm{RGB}}_j$ is a head-mounted RGB image and $s_j$
comprises 27 joint positions, base angular velocity, projected gravity,
and two gripper states.

The policy predicts a full reference chunk
$\mathbf A_t^{\mathrm{full}}\in\mathbb R^{H_{\mathrm{pred}}\times54}$
with $H_{\mathrm{pred}}=48$ on a 50-Hz grid anchored at the latest state
timestamp. Each row is
\begin{equation}
\mathbf a_{j|t}^{\mathrm{full}}=
[\Delta h,\bar{\mathbf g},\mathbf v^{xy},\omega^z,
\mathbf p^{\mathrm{full}},\mathbf q^{wa},\mathbf r^{\mathrm{grip}}]_{j|t}
\in\mathbb R^{54}.
\label{eq:full_action}
\end{equation}
Here, $\Delta h\in\mathbb R$ denotes the root-height increment,
$\bar{\mathbf g}\in\mathbb R^3$ the projected gravity vector,
$\mathbf v^{xy}\in\mathbb R^2$ the planar base velocity, and
$\omega^z\in\mathbb R$ the base yaw rate. The remaining terms are ten whole-body keypoint positions
$\mathbf p^{\mathrm{full}}\in\mathbb R^{30}$, waist--arm joint targets
$\mathbf q^{wa}\in\mathbb R^{15}$, and gripper commands
$\mathbf r^{\mathrm{grip}}\in\mathbb R^2$. All 54 fields are supervised.

For execution, the keypoint block retains only the left/right knees and
ankles, giving $\mathbf p^{\mathrm{lower}}\in\mathbb R^{12}$ and
\begin{equation}
\mathbf a_{j|t}=
[\Delta h,\bar{\mathbf g},\mathbf v^{xy},\omega^z,
\mathbf p^{\mathrm{lower}},\mathbf q^{wa},\mathbf r^{\mathrm{grip}}]_{j|t}
\in\mathbb R^{36}.
\label{eq:action}
\end{equation}
Keypoints use root-heading-aligned coordinates. The server returns the
first $H_{\mathrm{exec}}=24$ full-reference rows; the execution layer
selects their 36 control fields and retains the corresponding 54-D
references for committed-prefix construction.

\subsection{DQ-Flow Policy Architecture}
\label{sec:policy}
\label{sec:query}

DQ-Flow uses depth and action queries to extract information from a shared RGB--proprioceptive
spatiotemporal memory (Fig.~\ref{fig:overview}(a)). During training, depth supervision shapes the depth-query representation; the pooled action-query representation then conditions reference
generation through a residual adapter.

\textit{Shared observation encoding.}
A ResNet-18~\cite{he2016resnet}, shared across the five observation frames, encodes each RGB frame.
Spatial softmax on the final feature map produces a 64-D visual vector, which
is concatenated with the normalized 35-D proprioception to form
$\mathbf h_j\in\mathbb R^{99}$.
In parallel, the ResNet feature map is pooled and projected into 15 visual tokens per frame.
Appending one projected proprioceptive token to each frame and adding
temporal and modality embeddings yields shared spatiotemporal memory
$\mathbf M_t\in\mathbb R^{80\times256}$, where 256 denotes the embedding dimension of each memory token.

\textit{Depth--action query interaction.}
Learnable depth queries
$\mathbf Q_d^{(0)}\in\mathbb R^{N_d\times256}$
and action queries
$\mathbf Q_a^{(0)}\in\mathbb R^{N_a\times256}$
initialize $\mathbf X^{(0)}=[\mathbf Q_d^{(0)};\mathbf Q_a^{(0)}]$,
where $N_d$ and $N_a$ denote the two query-group sizes.
Two mixer layers apply cross-attention to $\mathbf M_t$, followed by masked
self-attention and a feed-forward network.
With depth/action block ordering, the additive self-attention mask is

\begin{equation}
\mathbf B=
\begin{bmatrix}
\mathbf 0_{N_d\times N_d}
&
-\infty\,\mathbf 1_{N_d\times N_a}
\\
\mathbf 0_{N_a\times N_d}
&
\mathbf 0_{N_a\times N_a}
\end{bmatrix}.
\label{eq:query_mask}
\end{equation}

Rows index queries and columns index keys/values.
$0$ permits attention and $-\infty$ blocks it. Thus, depth queries attend only to depth queries, 
whereas action queries attend to both depth and action queries. 
This asymmetric interaction allows action queries to use depth-supervised features 
while preventing action features from directly influencing the depth-query pathway.

\textit{Residual action conditioning.}
After applying a final LayerNorm to the mixer outputs and performing group-wise mean pooling, we obtain summaries
$\mathbf u_d,\mathbf u_a\in\mathbb R^{256}$.
The action summary updates the latest observation feature through a
residual adapter:
\begin{equation}
\begin{aligned}
\widetilde{\mathbf h}_t
&=
\mathbf h_t
+\mathbf W_a\operatorname{LN}_a(\mathbf u_a)
+\mathbf b_a,\\
\mathbf z_t
&=
\operatorname{vec}
(\mathbf h_{t-4:t-1},\widetilde{\mathbf h}_t).
\end{aligned}
\label{eq:query_conditioning}
\end{equation}
Here $\operatorname{LN}_a$ denotes LayerNorm, and
$\operatorname{vec}$ concatenates the five observation features.
The adapter parameters
$\mathbf W_a\in\mathbb R^{99\times256}$ and
$\mathbf b_a\in\mathbb R^{99}$ are initialized to zero, 
so that \(\widetilde{\mathbf h}_t=\mathbf h_t\) at initialization and the model initially recovers the baseline observation conditioning.
A temporal U-Net then generates the full reference chunk conditioned on
$\mathbf z_t\in\mathbb R^{495}$.

\textit{Training-only depth branch.}
A feature pyramid network (FPN) fuses the latest RGB frame's layer-2--4
features and applies feature-wise linear modulation (FiLM) across channels
using $\mathbf u_d$.
The resulting feature $\mathbf z_t^d$ conditions a pixel flow-matching
U-Net for depth prediction.
This auxiliary depth-decoding branch supervises the depth queries through depth loss during
training and is skipped at deployment, while the depth queries are still retained 
and remain active together with the action queries.

\subsection{Policy Training and Inference}
\label{sec:training}

We jointly optimize action flow matching objective and auxiliary depth prediction objective.
The latter supervises the shared visual representation and depth-query
pathway during training.

\textit{Action flow matching.}
For a demonstration reference chunk
$\mathbf A_t^{\mathrm{full,demo}}\in\mathbb R^{H_{\mathrm{pred}}\times54}$,
let $\widetilde{\mathbf A}_t^{\mathrm{full,demo}}$ denote its normalized form.
We set
$\mathbf x_1^a=\widetilde{\mathbf A}_t^{\mathrm{full,demo}}$
and sample
$\mathbf x_0^a\sim\mathcal N(\mathbf 0,\mathbf I)$.
We then sample a flow time $\rho\in[0,1)$, distinct from physical time,
and construct the flow-matching path~\cite{lipman2023flow}
\begin{equation}
\mathbf x_\rho^a
=
(1-\rho)\mathbf x_0^a+\rho\mathbf x_1^a,
\qquad
\mathbf v_a^\star
=
\mathbf x_1^a-\mathbf x_0^a.
\label{eq:action_path}
\end{equation}
where $\mathbf x_1^a,\mathbf x_0^a\in \mathbb R^{H_{\mathrm{pred}}\times54}$.
The temporal U-Net
$v_\theta^a(\mathbf x_\rho^a,\rho,\mathbf z_t)$
predicts the flow velocity conditioned on the observation representation $\mathbf z_t$.
The action objective is
\begin{equation}
\mathcal L_{\mathrm{act}}
=
\mathbb E\left[
\frac{
\left\|
v_\theta^a(\mathbf x_\rho^a,\rho,\mathbf z_t)
-\mathbf v_a^\star
\right\|_F^2
}{
54H_{\mathrm{pred}}
}
\right].
\label{eq:action_loss}
\end{equation}

\textit{Privileged depth supervision.}
The auxiliary branch predicts the latest aligned depth image in
normalized log-depth space using the same flow-matching formulation.
Let $\mathbf d_1$ denote the clamped, normalized log-depth target,
$\boldsymbol\epsilon_d\sim\mathcal N(\mathbf 0,\mathbf I)$ the initial
noise, and $\rho_d\in[0,1)$ the sampled depth flow time.
We define
\begin{equation}
\mathbf{d}_{\rho_d}
=
(1-\rho_d)\boldsymbol{\epsilon}_d+\rho_d\mathbf{d}_1,
\quad
\mathbf{v}_d^\star
=
\mathbf{d}_1-\boldsymbol{\epsilon}_d.
\label{eq:depth_path}
\end{equation}
The depth flow network
$v_\psi^d(\mathbf d_{\rho_d},\rho_d,\mathbf z_t^d)$
predicts $\mathbf v_d^\star$.
For endpoint supervision, the corresponding depth estimate is
\begin{equation}
\widehat{\mathbf d}_1
=
\mathbf d_{\rho_d}
+
(1-\rho_d)
v_\psi^d(\mathbf d_{\rho_d},\rho_d,\mathbf z_t^d).
\label{eq:depth_endpoint}
\end{equation}
The depth objective combines squared flow-velocity error, absolute
endpoint error, and absolute spatial-gradient error, averaged over
originally valid pixels or valid horizontal/vertical neighboring pairs:
\begin{equation}
\mathcal L_{\mathrm{depth}}
=
\mathcal L_{\mathrm{FM}}^d
+
\lambda_{\mathrm{rec}}\mathcal L_{\mathrm{rec}}^d
+
\lambda_{\mathrm{grad}}\mathcal L_{\mathrm{grad}}^d.
\label{eq:depth_loss}
\end{equation}
where the latter two terms supervise the reconstructed endpoint and its spatial gradients over valid pixels.

The full training objective is
\begin{equation}
\mathcal L
=
\mathcal L_{\mathrm{act}}
+
\lambda_d\mathcal L_{\mathrm{depth}}.
\label{eq:total_loss}
\end{equation}

\textit{Online inference.}
Starting from Gaussian noise, $K_{\mathrm{FM}}$ Euler steps of size
$1/K_{\mathrm{FM}}$ and inverse normalization produce
$\mathbf A_t^{\mathrm{full}}$. Both query groups remain active, while
the depth FPN, query-derived FiLM modulation, and depth decoder are
skipped. Inference uses only RGB and proprioception.

\subsection{Hybrid Whole-Body Execution}
\label{sec:interface}
\label{sec:tracker}

To faithfully execute the denoised references, we introduce a hybrid reference interface that combines 
RL-based tracking for lower-body locomotion with a numerically solved joint target for precise
upper-body tracking (Fig.~\ref{fig:overview}(b)). Root references alone do not uniquely determine lower-body posture. We therefore augment them with the root-heading-aligned keypoint
positions in Eq.~\ref{eq:action}.

\begin{figure}[t]
    \centering
    \includegraphics[width=\columnwidth]{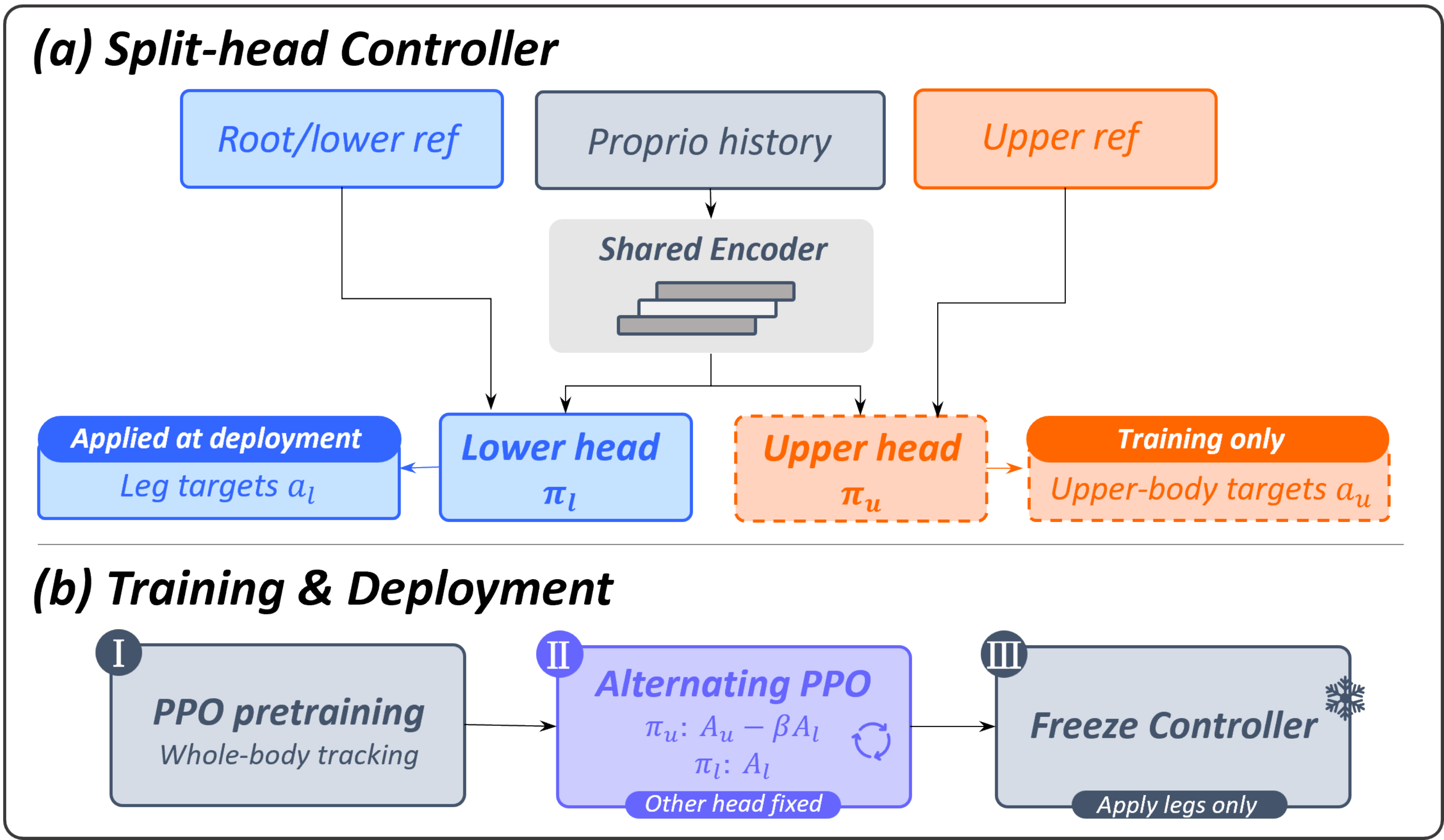}
    \caption{RL controller architecture and training.
    (a) A shared encoder feeds lower- and upper-body policy
    heads conditioned on their respective references.
    (b) Motion-capture-based PPO pretraining is followed by
    alternating head updates with the other head fixed.
    The controller is frozen at deployment, and only its
    leg targets are applied.}
    \label{fig:rl_controller}
\end{figure}

\textit{Controller training.}
A split-head policy is first pretrained on human motion-capture data
using PPO and heading-frame-aligned whole-body tracking rewards (Fig.~\ref{fig:rl_controller}(a)).
Both heads observe proprioception and their part-specific reference. 
Following adversarial training approaches~\cite{shi2024rethinking,shi2026adversarial},
we then alternate head updates while holding the other fixed (Fig.~\ref{fig:rl_controller}(b)).
Upper-body updates use $A_u-\beta A_l$, where $A_u$ and $A_l$ are
tracking reward advantages and the curriculum coefficient $\beta$ controls
adversarial pressure. The lower head learns to track under these attacking conditions.
The resulting controller is frozen across upper-policy training and
evaluation; only its leg targets are applied at deployment.

At each 50-Hz control cycle $c$, the tracker receives proprioceptive
history together with a five-row reference window containing the current
row $j_c$ and four future root/lower-body references. Future height targets
accumulate the intervening height increments.
Let $\mathbf q_c^{\mathrm{RL}}$ denote the leg targets embedded in the
full-body motor ordering, and let $\mathcal I_{wa}$ index the waist--arm joints.
The synchronized waist--arm targets overwrite the corresponding joint
entries, while gripper commands are routed separately:
\begin{equation}
\mathbf{q}_c^{\mathrm{des}}
=
\operatorname{Overwrite}_{\mathcal{I}_{wa}}
(\mathbf{q}_c^{\mathrm{RL}},\mathbf{q}_{j_c|t_i}^{wa}),
\quad
\mathbf{r}_c^{\mathrm{cmd}}
=
\mathbf{r}_{j_c|t_i}^{\mathrm{grip}}.
\label{eq:hybrid}
\end{equation}
A 500-Hz local position loop tracks the merged joint targets.

During demonstration collection, motion-capture retargeting and
inverse kinematics supply references through the same interface
(Fig.~\ref{fig:overview}(c)); RGB, proprioception, reference trajectories,
and aligned depth are recorded for training.

\subsection{Timestamp-Aligned Reference-Chunk Execution}
\label{sec:execution}

Policy inference runs asynchronously while the active reference chunk
continues to execute.
We adopt RTC-style committed-prefix execution~\cite{black2025rtc} to preserve references
already scheduled for execution.
In our hybrid stack, timestamp alignment maps replacement chunks onto the execution timeline, 
and atomic handoffs synchronize the root/lower-body, waist-arm, and gripper reference paths.

For request $i$, let $t_i$ denote the action-start timestamp,
$\widetilde{\mathbf A}_i^{\mathrm{full},\rho}$ the normalized full
reference trajectory at flow time $\rho$, and
$\mathbf B_i^{\mathrm{full}}\in\mathbb R^{p_i\times54}$ the committed
prefix.
The prefix is constructed by resampling the still-valid suffix of the
active full reference chunk onto the new plan's time grid, where
$0\leq p_i\leq H_{\mathrm{exec}}$ is the number of committed rows.

With request-fixed Gaussian noise $\boldsymbol\epsilon_i$, the committed
rows are constrained during flow integration as
\begin{equation}
\begin{aligned}
\widetilde{\mathbf A}_{i,0:p_i-1}^{\mathrm{full},\rho_k}
&\leftarrow
(1-\rho_k)\boldsymbol\epsilon_{i,0:p_i-1}
+\rho_k\widetilde{\mathbf B}_i^{\mathrm{full}},\\
\widetilde{\mathbf A}_{i,0:p_i-1}^{\mathrm{full},1}
&\leftarrow
\widetilde{\mathbf B}_i^{\mathrm{full}},
\end{aligned}
\label{eq:rtc_prefix}
\end{equation}
where $\rho_k=k/K_{\mathrm{FM}}$, $k=0,\ldots,K_{\mathrm{FM}}-1$.
The first assignment precedes each Euler evaluation and the second fixes
the final prefix; the remaining rows are generated freely. Bootstrap uses $p_i=0$.

A returned chunk atomically replaces the active plan only when its
request identifier and action-start timestamp match the outstanding request.
Execution then resumes from the row corresponding to the current time,
skipping elapsed rows.
Root/lower-body, waist--arm, and gripper references are always read from
the same plan snapshot, preserving synchronization across control paths.
If no valid replacement arrives before the active chunk expires, its
final reference is held without accumulating further height
increments.

\section{Experiments}
\label{sec:experiments}

We evaluate task success, component contributions, task progression,
and execution reliability. Upper-policy comparisons use the same frozen
controller and execution procedure to control downstream settings.

\begin{table*}[t]
\centering
\caption{Base-policy comparison and DQ-Flow ablation: strict success within 60~s
(20 trials per method/task). DepthSup denotes training-only depth
supervision; Query denotes query conditioning
(\yesmark/\nomark: enabled/disabled). The bottom four rows form the
FM U-Net $2\times2$ ablation. All methods share the execution stack.}
\label{tab:upper_ablation}
\small
\begin{tabular*}{\textwidth}
{@{\extracolsep{\fill}}cccccccc@{}}
\toprule
Variant & DepthSup & Query & T1 & T2 & T3 & T4 & Overall \\
\midrule
ACT
& \nomark & \nomark
& 12/20 (60\%) & 2/20 (10\%) & 3/20 (15\%) & 1/20 (5\%)
& 18/80 (22.50\%) \\
DP U-Net
& \nomark & \nomark
& 10/20 (50\%) & 6/20 (30\%) & 4/20 (20\%) & 5/20 (25\%)
& 25/80 (31.25\%) \\
FM Transformer
& \nomark & \nomark
& 5/20 (25\%) & 3/20 (15\%) & 3/20 (15\%) & 2/20 (10\%)
& 13/80 (16.25\%) \\
\midrule
FM U-Net (Base)
& \nomark & \nomark
& 12/20 (60\%) & 8/20 (40\%) & 6/20 (30\%) & 10/20 (50\%)
& 36/80 (45.00\%) \\
Depth-only
& \yesmark & \nomark
& 14/20 (70\%) & 13/20 (65\%) & 9/20 (45\%) & 12/20 (60\%)
& 48/80 (60.00\%) \\
Query-only
& \nomark & \yesmark
& 11/20 (55\%) & 9/20 (45\%) & 14/20 (70\%) & 9/20 (45\%)
& 43/80 (53.75\%) \\
\textbf{DQ-Flow}
& \yesmark & \yesmark
& \textbf{15/20 (75\%)}
& \textbf{15/20 (75\%)}
& \textbf{15/20 (75\%)}
& \textbf{16/20 (80\%)}
& \textbf{61/80 (76.25\%)} \\
\bottomrule
\end{tabular*}
\end{table*}

\subsection{Experimental Setup and Evaluation Protocol}
\label{sec:experimental_setup}

\textbf{Platform and deployment.}
A 27-DoF humanoid carries grippers and a head-mounted ZED Mini stereo
camera. Demonstrations include left RGB images and aligned SDK depth;
online control uses only $320\times180$ RGB images and proprioception.
The upper policy runs offboard on an NVIDIA RTX 4090 over Ethernet;
the RL controller runs on the onboard NVIDIA Orin. All upper policies
use the same frozen RL checkpoint and execution procedure
(Sec.~\ref{sec:execution}), with $p_i=9$ committed rows during replanning
and identical refresh-trigger settings within each task.

\textbf{Training settings.}
For each task, every method uses the same 100 demonstrations to train a
task-specific policy. Base-policy comparisons follow each implementation's
default network and training configuration. The four FM U-Net ablation
variants instead share the same training schedule and deployment settings,
differing only in depth supervision and query conditioning. Each model's
final checkpoint is evaluated, without selection based on real-robot test
performance. Query-enabled variants use $N_d=N_a=8$; depth-supervised
variants use $\lambda_d=0.05$, $\lambda_{\mathrm{rec}}=0.2$, and
$\lambda_{\mathrm{grad}}=0.1$, otherwise $\lambda_d=0$.
FM inference uses $K_{\mathrm{FM}}=8$ Euler steps.

\textbf{Tasks and evaluation protocol.}
The tasks range from grasping to multi-stage whole-body manipulation (Fig.~\ref{fig:task_overview})
Specifically, \textbf{T1} contains \emph{grasp} only; \textbf{T2} consists of \emph{grasp},
\emph{move-and-place}, and \emph{stand}; \textbf{T3} consists of \emph{grasp}, \emph{squat-and-place}, and
\emph{stand}; and \textbf{T4} consists of \emph{grasp}, \emph{turn-and-place}, and \emph{close-and-stand}.

Objects are randomly placed within demonstrated ranges, and the robot
is manually reset within training-time position and posture ranges.
Each method has 20 trials per task; Base trials are shared between the
base-policy comparison and ablation.

Stage outcomes are annotated from robot states and videos 
using predefined grasp, placement, and state-transition criteria. 
Timing starts at policy-inference mode entry. 
Strict success requires all stages in order within 60~s,
including standing recovery on T2/T3 and full drawer closure with standing
recovery on T4. Drops, collisions, loss of balance, and human safety
interventions count as failures; no trials are excluded. Execution may
continue after 60~s for diagnostics, but late completions remain strict
failures.

For $n_j$ trials completing all stages through stage $j$ and $n_0=20$,
conditional and cumulative completion rates are $n_j/n_{j-1}$ and
$n_j/20$. Stage counts include separately marked late completions.
Hesitation is labeled offline as more than 10~s without visually apparent
motion between stages.

\subsection{Base-Policy Comparison and DQ-Flow Ablation}
\label{sec:upper_ablation}

\textbf{Compared policies.}
We compare ACT, Diffusion Policy with U-Net (DP U-Net), and flow matching
with Transformer or temporal U-Net backbones (FM Transformer and
FM U-Net). All share the observation history, reference representation,
demonstrations, controller, and evaluation protocol. Among these base
policies, FM U-Net has the highest observed aggregate strict success
(Table~\ref{tab:upper_ablation}) and serves as the ablation base.
The lower success rate of FM Transformer may partly stem from
sensitivity to hyperparameter choices, as also reported for
Transformer backbones in diffusion-policy
experiments~\cite{chi2023diffusion}.

The $2\times2$ variants are defined here:
\emph{Base} is FM U-Net without either component;
\emph{Depth-only} adds the auxiliary depth objective using encoder visual
features directly, without query modulation of either branch;
\emph{Query-only} adds both query groups but uses only action supervision;
and \emph{DQ-Flow} combines query conditioning and depth supervision.
Base and Depth-only share the action-branch architecture; Query-only and
DQ-Flow share the online architecture. Query-only is not initialized from
a depth-supervised model. All variants deploy with RGB and proprioception.

\textbf{Component effects.}
DQ-Flow achieves the highest aggregate success (76.25\%), outperforming Base by 31.25 points. Depth supervision alone improves all four tasks, whereas query conditioning shows task-dependent gains (Table~\ref{tab:upper_ablation}).
Together, these results suggest complementary contributions from depth
supervision and query-based action conditioning.

\subsection{Task-Progression and Failure-Mode Analysis}
\label{sec:behavior}

The aggregate success rates establish that DQ-Flow improves task
completion but do not reveal where the improvement arises.
We therefore analyze stage completion and T3 reference predictions to locate the
observed gains.

\textbf{Success decomposition.}
To locate the observed gains, we decompose multi-stage completion as
\begin{equation}
P(\mathrm{complete})=
P(\mathrm{grasp})P(\mathrm{complete}\mid\mathrm{grasp}).
\label{eq:success_decomposition}
\end{equation}
Completion includes late trials; strict success additionally imposes the
60-s deadline.

Fig.~4(b) shows distinct effects on grasp acquisition.
Relative to Base, Depth-only improves grasp completion on T1, T2, and T4
and matches it on T3, whereas Query-only yields fewer successful grasps
on all four tasks. DQ-Flow shows mixed effects on grasp acquisition,
improving T1 and T2, matching T4, and slightly decreasing T3.

Post-grasp progression shows a different trend. Relative to Base,
Depth-only improves conditional completion on T2 and T4 but slightly
decreases it on T3. Query-only improves conditional completion on all
three multi-stage tasks despite its lower grasp counts. DQ-Flow provides
the strongest and most consistent post-grasp gains, increasing
conditional completion by 38.5, 31.3, and 35.3 percentage points on
T2--T4, respectively.

These trends suggest complementary roles for the two components.
Depth supervision more consistently benefits grasp acquisition, whereas
query conditioning appears more useful for post-grasp progression,
consistent with its role in aggregating temporal visual and proprioceptive
context. Their combination therefore appears to benefit both precise
object interaction and subsequent whole-body task execution.

\textbf{Low-motion planning during hesitation.}
The success decomposition suggests that query conditioning is particularly
beneficial after grasp. We therefore analyze post-grasp hesitation in T3,
where complete logs are available for all 20 trials per variant.
Prolonged hesitation occurs in 7/20 Base and 5/20 Depth-only trials,
but in none of the Query-only or DQ-Flow trials. Inference continues
during these episodes, with a median latency of approximately 23~ms.

To examine whether hesitation is reflected in the generated references,
we compare planned waist--arm motion during hesitation with the subsequent
squat-and-place phase. For chunk $i$, we define the dimension-normalized
net motion rate of its freely generated suffix as
\begin{equation}
V_i=
\frac{\left\|\mathbf q^{wa}_{i,H_{\mathrm{exec}}-1}
-\mathbf q^{wa}_{i,p_i}\right\|_2}
{\sqrt{d_{wa}}(H_{\mathrm{exec}}-1-p_i)\Delta t},
\label{eq:plan_progress}
\end{equation}
where $d_{wa}=15$, $H_{\mathrm{exec}}=24$, $p_i=9$, and
$\Delta t=0.02$~s. Lower $V_i$ indicates less net waist--arm motion.

\begin{figure*}[t]
\centering
\includegraphics[width=\textwidth]
{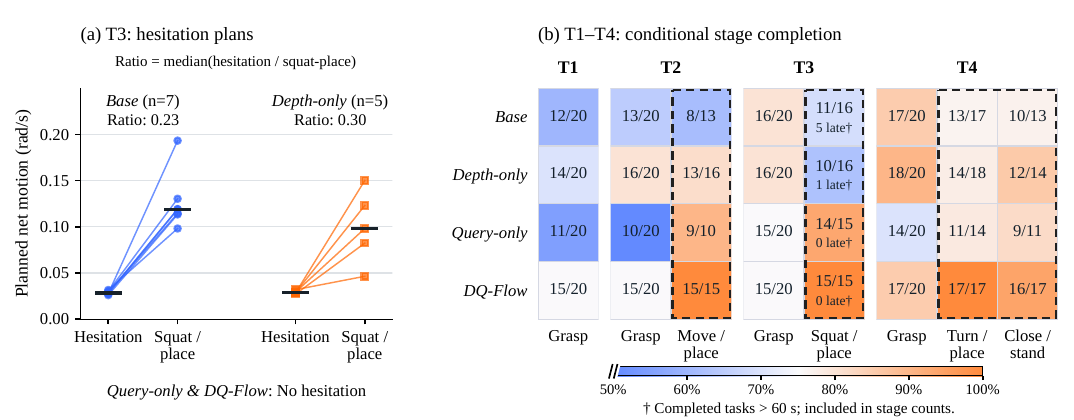}
\caption{Task-progression analysis. (a) T3 planned net waist–arm motion during hesitation and subsequent squat-and-place; bars denote rollout medians. Query-only and DQ-Flow exhibit no prolonged hesitation. (b) Conditional stage completion for T1–T4; dashed boxes denote post-grasp stages and † marks completion after 60 s; T2/T3 stand stages are omitted because all trials reaching these stages completed them.}
\label{fig:behavior_diagnostics}
\end{figure*}

All 12 hesitation trials show lower $V_i$ than in the following
squat-and-place phase (Fig.~\ref{fig:behavior_diagnostics}(a)). 
The median hesitation-to-squat/place ratio is
0.232 for Base and 0.297 for Depth-only, while the corresponding
joint-velocity RMS ratios are 0.151 and 0.095.

These results associate hesitation with continued inference but
low-motion reference generation. Its absence in the query-enabled
variants is consistent with their stronger post-grasp progression.

\subsection{Validation of the Hybrid Reference Interface}
\label{sec:interface_evaluation}

The upper-policy experiments hold downstream control settings fixed.
We therefore separately evaluate the hybrid reference interface 
against Joint-space and Decoupled alternatives 
under identical root and waist--arm commands.
\emph{Hybrid} explicitly tracks 4 lower-body keypoints;
\emph{Joint-space} tracks the 12 leg joints; \emph{Decoupled} receives
the same lower-body quantities as Hybrid but without the explicit
posture-tracking targets. Controllers share Isaac Gym training settings
and are evaluated in MuJoCo on 100 motion clips, each replayed 20 times.
To evaluate both nominal tracking and robustness to imperfect upstream references, 
we test each interface under clean and perturbed reference conditions.

\textbf{Reference perturbations.}
All interfaces receive zero-mean Gaussian root-command noise with
standard deviations of 0.05~m for height increment, 0.1 for projected gravity
(followed by renormalization), 0.25~m/s for planar velocity,
and 0.5~rad/s for yaw rate. Hybrid receives 0.05-m noise on the four knee/ankle keypoints;
Joint-space receives 0.15-rad offsets on the 12 leg joints. The latter is chosen to induce 
approximately 0.05-m keypoint displacement around the default pose. 
Waist--arm commands remain clean, and both conditions 
are scored against the original unperturbed motions.

Table~\ref{tab:interface_tracking} reports root height error
$E_{\mathrm h}$~(m), global orientation error $E_{\mathrm{ro}}$~(rad), 
linear velocity error $E_{\mathrm{rl}}$~(m/s), and lower-/upper-body
heading-local mean per-joint position errors (MPJPE),
$E_{\mathrm{mpjpe}}^{\mathrm l}$ and $E_{\mathrm{mpjpe}}^{\mathrm u}$~(m).
Heading-local position errors remove root yaw to assess body configuration.

\begin{table}[t]
\centering
\caption{Mean tracking errors over 100 motion clips $\times$ 20 replays
per interface. Clean references are unperturbed. Lower is better; bold marks
the best value within each condition.}
\label{tab:interface_tracking}
\footnotesize
\setlength{\tabcolsep}{2pt}
\begin{tabularx}{\columnwidth}
{@{}l*{5}{>{\centering\arraybackslash}X}@{}}
\toprule
Interface & $E_{\mathrm h}$ & $E_{\mathrm{ro}}$
& $E_{\mathrm{rl}}$ & $E_{\mathrm{mpjpe}}^{\mathrm l}$
& $E_{\mathrm{mpjpe}}^{\mathrm u}$ \\
\midrule
\multicolumn{6}{c}{\textit{Clean references}} \\
\addlinespace[2pt]
Joint-space & 0.030 & 0.144 & \textbf{0.210} & 0.061 & \textbf{0.042} \\
Decoupled & 0.031 & 0.151 & 0.227 & 0.072 & 0.046 \\
Hybrid & \textbf{0.027} & \textbf{0.143} & 0.212
& \textbf{0.058} & \textbf{0.042} \\
\midrule
\multicolumn{6}{c}{\textit{Perturbed references}} \\
\addlinespace[2pt]
Joint-space & \textbf{0.036} & 0.249 & 0.283 & 0.082 & 0.056 \\
Decoupled & 0.070 & 0.323 & 0.429 & 0.121 & 0.055 \\
Hybrid & 0.038 & \textbf{0.217} & \textbf{0.264}
& \textbf{0.071} & \textbf{0.047} \\
\bottomrule
\end{tabularx}
\end{table}

With clean references, Hybrid matches or outperforms Joint-space on all metrics
except linear velocity, where the two are comparable. 
Under perturbed references, Hybrid achieves the lowest error 
in four of five metrics, reducing orientation and lower-body position errors 
by 12.9\% and 13.4\% relative to Joint-space, respectively. 
Decoupled performs substantially worse in root and lower-body tracking 
despite receiving the same lower-body quantities as Hybrid, 
highlighting the importance of explicit posture targets. 
These results support using keypoints as posture guidance 
while leaving joint-level realization to the feedback controller.

\subsection{Runtime and Asynchronous Execution}
\label{sec:runtime}

The asynchronous execution stack maintains reference availability 
within both timing budgets in the recorded steady-state deployment. 
The independent trace characterizes the eight-step FM policy running on an RTX 4090 with the controller on the onboard Orin. 
Observation-to-apply latency is measured from the request's latest state timestamp to first controller use. 
Across 1,076 steady-state chunk applications, 
P99 observation-to-apply latency is 65.35 ms; 
all but two cold-start RL evaluations satisfy the 20-ms control period (Table~\ref{tab:runtime}).

\begin{table}[t]
\centering
\caption{Independent deployment timing (ms). Steady-state summaries exclude the
first reference-chunk application and two cold-start RL evaluations.}
\label{tab:runtime}
\footnotesize
\begin{tabular*}{\linewidth}
{@{\extracolsep{\fill}}crrrr@{}}
\toprule
Measurement & $n$ & P50 & P99 & Max \\
\midrule
Observation-to-apply & 1076 & 61.92 & 65.35 & 82.57 \\
RL computation & 15181 & 4.31 & 6.43 & 13.91 \\
\bottomrule
\end{tabular*}
\end{table}

\textbf{Reference availability.}
For committed-prefix length $p_i$, row spacing $\Delta t=0.02$~s,
and tracker window $F_{\mathrm{RL}}=5$, the refresh and full-context
budgets are
\begin{equation}
\begin{aligned}
D_{\mathrm{refresh}}&=p_i\Delta t,\\
D_{\mathrm{context}}&=\max(0,p_i-F_{\mathrm{RL}}+1)\Delta t.
\end{aligned}
\label{eq:execution_budgets}
\end{equation}
The latter reserves the tracker's future rows.
Both budgets share the latency origin, giving 180 and 100~ms,
respectively, for $p_i=9$.
All 1,076 steady-state applications meet both budgets, with no
recorded receive or commit deadline misses.

\begin{figure}[t]
\centering
\includegraphics[width=\linewidth]
{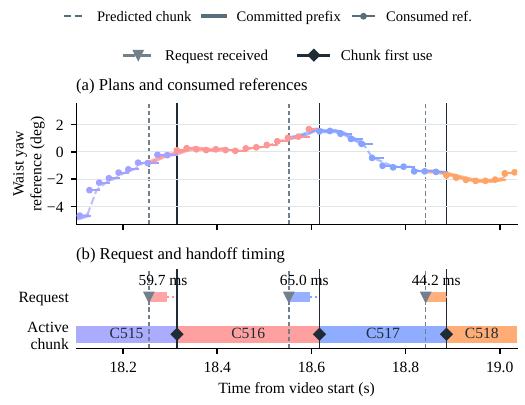}
\caption{Three T4 handoffs. (a) Predicted waist-yaw references, committed prefixes,
and consumed references. (b) Request reception (dashed) and first use
(solid). The preceding chunk executes during inference; replacements
enter within their nine-row committed prefixes.}
\label{fig:recorded_handoff}
\end{figure}

\textbf{Recorded handoffs.}
Across three T4 handoffs (Fig.~\ref{fig:recorded_handoff}), the preceding
chunk executes for 44.2--65.0~ms after server request reception.
Replacements enter at rows 4, 4, and 3 (zero-based), within the nine-row
committed prefixes. Resampling reproduces these prefixes to within
$1.8\times10^{-7}$ across the 36 execution fields. 
The three recorded T4 handoffs preserve synchronized committed references across all 36 execution fields, 
with replacement chunks entering within their nine-row committed prefixes. 
Together, the timing and handoff measurements demonstrate timely reference delivery 
and coordinated execution in the recorded deployment segments.

\section{Conclusion}
\label{sec:conclusion}

We presented an integrated framework for humanoid whole-body loco-manipulation, centered on DQ-Flow, a depth-supervised query flow-matching policy for structured whole-body reference generation, together with a hybrid whole-body execution stack. Across four real-robot tasks, DQ-Flow achieves 61/80 strict successes (76.25\%), compared with 36/80 (45.00\%) for FM U-Net under identical execution settings. Ablations show complementary roles of depth supervision in grasp acquisition and query conditioning in post-grasp progression, while interface and timing evaluations support the hybrid execution design. Future work will investigate multi-task learning, broader generalization, cross-stage recovery, and onboard inference.

\section*{Acknowledgment}
OpenAI ChatGPT and Codex assisted with manuscript drafting and editing
(Abstract and Sections I--V), analysis scripts (Section IV), and
figure/table preparation. The authors are responsible for verifying all
technical content, citations, experimental data, and claims.

\bibliographystyle{IEEEtran}
\bibliography{reference}

\end{document}